\documentclass[letterpaper]{article} % DO NOT CHANGE THIS
\usepackage[preprint]{aaai2027}  % DO NOT CHANGE THIS
\usepackage[hyphens]{url}  % DO NOT CHANGE THIS
\usepackage{graphicx} % DO NOT CHANGE THIS
\usepackage{natbib}  % DO NOT CHANGE THIS AND DO NOT ADD ANY OPTIONS TO IT
\usepackage{caption} % DO NOT CHANGE THIS AND DO NOT ADD ANY OPTIONS TO IT
\usepackage{amsmath}
\usepackage{amssymb}
\usepackage{booktabs}
\usepackage{multirow}
\title{PaDO: Bridging Sparse Detection and Dense Occupancy \\ for 3D Panoptic Driving Scene Understanding}
\author{
    Hanyoung An\textsuperscript{\rm 1}\equalcontrib,
    Sungwoo Park\textsuperscript{\rm 1}\equalcontrib,
    Suhyeon Lee\textsuperscript{\rm 2}\thanks{Co-corresponding authors.},
    Hongje Seong\textsuperscript{\rm 1}\footnotemark[2]
}
\affiliations{
    \textsuperscript{\rm 1}School of Electrical and Computer Engineering, University of Seoul\\
    \textsuperscript{\rm 2}Intelligent Semiconductor Device Research Center, Korea Electronics Technology Institute
}
\begin{document}

\maketitle

\begin{abstract}
Camera-based 3D panoptic occupancy prediction requires both dense scene understanding and consistent foreground instance modeling. Semantic occupancy provides dense scene representations, whereas 3D detection provides sparse but explicit object-level cues. Existing panoptic occupancy methods mainly derive instance cues from occupancy-side representations or combine object-level predictions after separate decoding, while multi-task frameworks do not directly couple the two representations for panoptic prediction. We propose PaDO, which jointly updates detection and occupancy queries through query-level interaction and feeds their shared context back to image features using learnable interaction tokens. An occupancy--detection alignment loss further reduces the mismatch between object-level and voxel-level supervision, allowing object cues to be consistently reflected in dense occupancy representations. Following previous work, we train PaDO for 24 epochs and achieve 21.8 RayPQ on Occ3D-nuScenes, outperforming the previous best by 24.6\% while maintaining competitive semantic occupancy and 3D detection performance. With a longer 48-epoch schedule, PaDO reaches 23.5 RayPQ. 
\end{abstract}

\begin{links}
    \link{Code}{https://github.com/cvlab-uos/PaDO}
\end{links}

\begin{figure*}[!t]
    \centering
    \includegraphics[width=\textwidth]{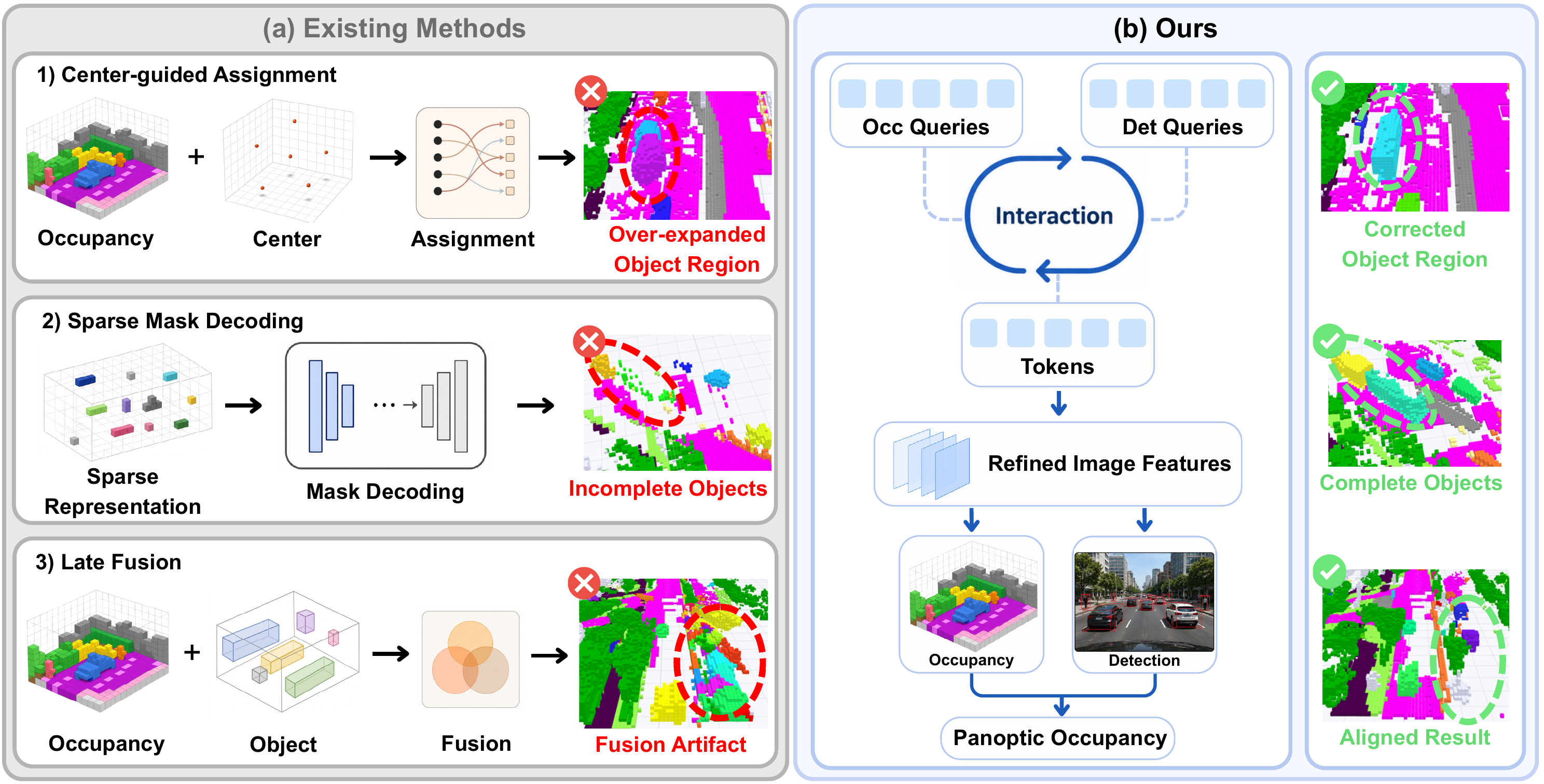}
\caption{
Motivation of PaDO.
\textbf{(a)} Existing methods often lack sufficient interaction between dense occupancy and object-level representations, leading to over-expanded object regions, incomplete instances, and fusion artifacts.
\textbf{(b)} PaDO couples occupancy and detection queries before panoptic prediction to improve foreground instance consistency.
}
    \label{fig:overview}
\end{figure*}

\section{Introduction}
Camera-based 3D panoptic occupancy prediction provides a unified 3D representation for autonomous driving by assigning semantic labels to occupied 3D regions and instance identities to foreground objects such as cars and pedestrians.
This representation integrates the complementary strengths of two widely studied perception tasks.
3D object detection localizes safety-critical foreground objects with compact bounding boxes, but it does not describe dense drivable regions, static structures, or background geometry.
In contrast, 3D semantic occupancy prediction represents dense scene layout in voxel space, but it does not distinguish individual foreground objects.
Panoptic occupancy therefore offers an object-aware dense 3D representation for intelligent vehicles.

However, combining dense occupancy and foreground instance reasoning is not straightforward. As illustrated in Fig.~\ref{fig:overview}(a), existing paradigms share a common limitation: object-level foreground cues do not sufficiently interact with dense occupancy representations before panoptic prediction. Center-guided assignment can cause over-expanded regions from the absence of explicit object extent~\cite{yu2024panoptic}; sparse mask decoding can yield incomplete objects from limited sparse support~\cite{liu2024fully}; and late fusion can produce artifacts from insufficient interaction between separately predicted outputs~\cite{marinello2025camera}.

To address this challenge, we propose \textbf{PaDO}, a \textbf{Pa}noptic occupancy prediction via \textbf{D}etection--\textbf{O}ccupancy interaction.
As shown in Fig.~\ref{fig:overview}(b), PaDO introduces detection-supervised object queries as explicit foreground representations and couples them with dense occupancy queries before the final panoptic prediction.
Occupancy queries, detection queries, and learnable interaction tokens are jointly updated in a unified query space, allowing scene-level and object-level information to interact during decoding.
The interaction tokens aggregate the shared detection--occupancy context and further refine image features, so that subsequent decoding stages access visual evidence conditioned on both dense scene layout and foreground object structure.

PaDO also addresses the objective mismatch between occupancy and detection.
Since query interaction alone does not guarantee that voxel-level occupancy supervision and object-level detection supervision produce consistent foreground representations, PaDO aligns matched occupancy and detection queries corresponding to the same object.
This encourages detection-derived object cues to be reflected in dense occupancy representations, improving foreground instance consistency while maintaining competitive semantic occupancy and detection performance.
Finally, PaDO constructs panoptic occupancy by composing dense semantic occupancy predictions with detection-derived foreground instance cues.

We evaluate PaDO on Occ3D-nuScenes and SurroundOcc.
On Occ3D-nuScenes, PaDO achieves state-of-the-art 3D panoptic occupancy performance, reaching \textbf{21.8 RayPQ} with 24 epochs of training and outperforming the previous best result by \textbf{24.6\%}. With a longer 48-epoch training schedule, PaDO further achieves \textbf{23.5 RayPQ}.
PaDO also maintains competitive semantic occupancy performance on Occ3D-nuScenes and SurroundOcc, as well as competitive 3D object detection performance on nuScenes.
Overall, PaDO combines dense semantic occupancy and sparse object detection in a unified framework for 3D panoptic occupancy prediction.

Our contributions are summarized as follows:
\begin{itemize}
\item We propose \textbf{PaDO}, a detection--occupancy interactive framework for camera-based 3D panoptic occupancy prediction, which couples dense occupancy representations with detection-supervised foreground object representations before panoptic prediction.

\item We design a unified interaction-and-alignment scheme for occupancy and detection representations, where learnable interaction tokens enable scene-level and object-level information exchange and alignment loss reduces the objective mismatch between voxel-level occupancy supervision and object-level detection supervision.

\item PaDO achieves state-of-the-art 3D panoptic occupancy performance on Occ3D-nuScenes, reaching \textbf{21.8 RayPQ} with 24 epochs of training and outperforming the previous best result by \textbf{24.6\%}, while maintaining competitive semantic occupancy and 3D object detection performance.

\end{itemize}

\begin{figure*}[t]
    \centering
    \includegraphics[width=0.95\textwidth]{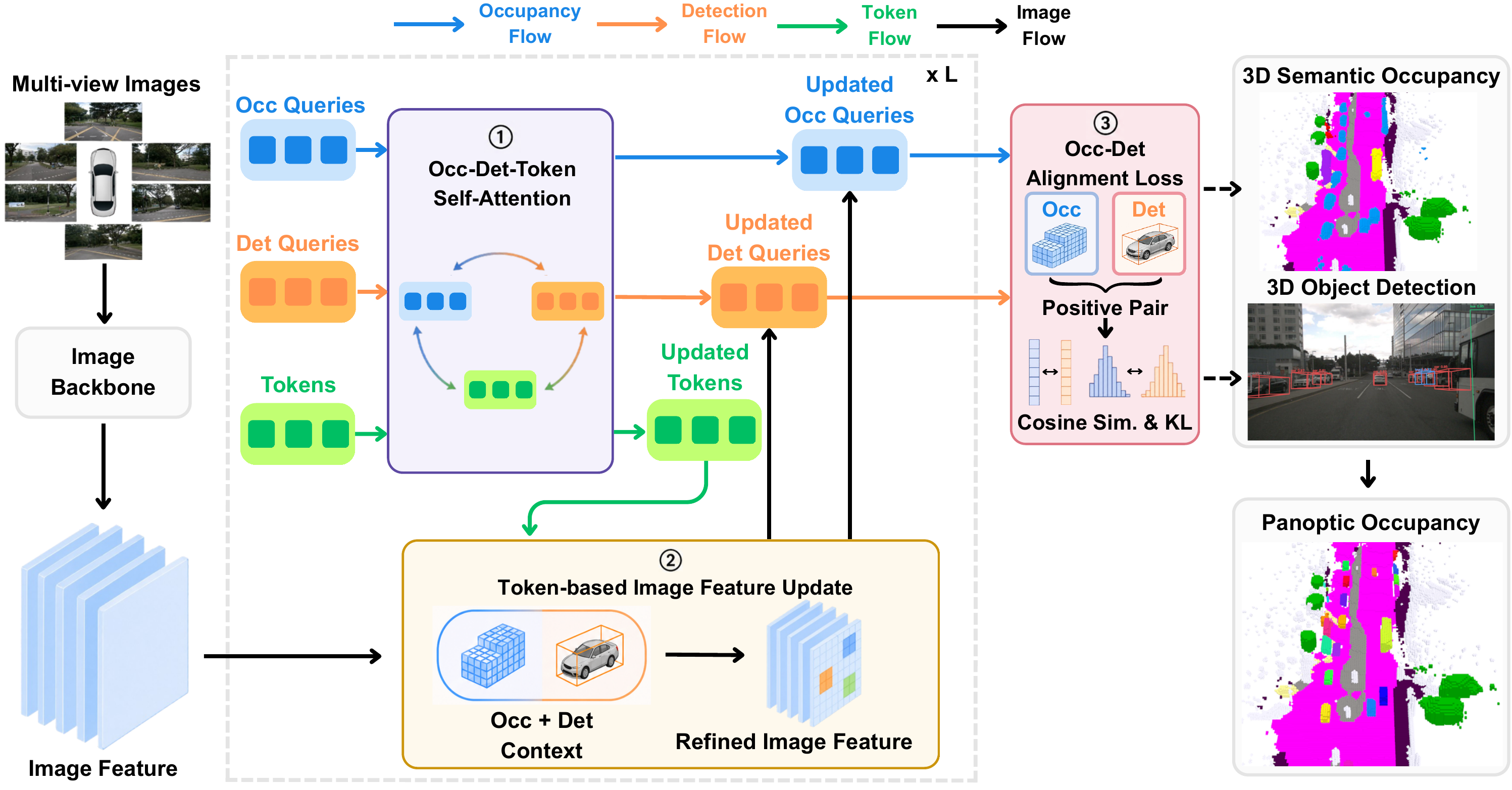}
    \caption{
    Overall framework of PaDO.    
    Occupancy queries, detection queries, and interaction tokens jointly update query and image features, while the occupancy--detection alignment loss regularizes final-layer foreground representations before panoptic composition.
    }
    \label{fig:framework}
\end{figure*}

\section{Related Work}

\noindent
\textbf{Sparse Detection and Dense Semantic Occupancy.}
Camera-based 3D detection represents foreground objects using query-based detectors~\cite{wang2022detr3d,liu2022petr}, BEV-based representations~\cite{philion2020lift,huang2021bevdet,li2023bevdepth,li2024bevformer}, and sparse temporal modeling~\cite{liu2023sparsebev,lin2022sparse4d}.
These methods provide compact object-level cues such as category, location, size, and orientation, but do not represent dense scene semantics.
In contrast, semantic occupancy prediction estimates voxel-level occupancy states and semantic labels for full-scene understanding~\cite{cao2022monoscene,tong2023scene,wei2023surroundocc,zhang2023occformer,huang2023tri}.
Recent approaches improve efficiency through BEV transformations~\cite{yu2023flashocc}, compact or prototype-based decoding~\cite{ma2024cotr,kim2025protoocc}, sparse representations~\cite{liu2024fully,wang2024opus,shi2024occupancy}, and alternative supervision strategies~\cite{pan2024renderocc,huang2024selfocc,chen2025alocc,zhu2026dr}.
Primitive-based methods further model scenes using Gaussians~\cite{huang2024gaussianformer,huang2025gaussianformer,zuo2025gaussianworld} or superquadrics~\cite{zuo2026quadricformer,yu2026superocc}.

\noindent
\textbf{Occupancy--Detection Learning.}
Recent works combine detection and occupancy through multi-task learning or by using one task to guide the other~\cite{zhou2024sogdet,kang2025maestro}.
UltimateDO and RM2Occ jointly predict detection and occupancy outputs~\cite{yu2024ultimatedo,11175587}, while M3Net~\cite{chen2025m3net} employs task-specific queries and a shared decoder for multiple 3D perception tasks.
Inverse++~\cite{ming2025inverse++} uses detection as auxiliary supervision, and OC-SOP~\cite{cao2025oc} injects object cues into semantic occupancy features.
GUIDE~\cite{hu2026guide} further extends detection toward fine-grained instance occupancy.
However, these approaches primarily target semantic occupancy, general multi-task perception, or object-centric obstacle modeling rather than full-scene panoptic occupancy.

\noindent
\textbf{Panoptic Scene Completion and Panoptic Occupancy.}
Panoptic scene completion extends dense 3D prediction with foreground instance modeling~\cite{cao2024pasco,shi2024panossc,gross2026ipformer}.
For camera-based panoptic occupancy, PanoOcc~\cite{wang2024panoocc} predicts semantic and instance information from a unified occupancy representation, while SparseOcc~\cite{liu2024fully} decodes instance masks from sparse 3D representations.
Panoptic-FlashOcc~\cite{yu2024panoptic} assigns instances using predicted centers, and InstanceBEV~\cite{li2025instancebev} and HyGE-Occ~\cite{kim2025hyge} enhance instance-aware scene representations through BEV modeling or geometric priors.
OffsetOcc~\cite{marinello2025camera} predicts differentiable object shapes and merges them with separately decoded semantic occupancy.
These methods mainly derive instance cues from occupancy-side representations or combine object-level and semantic predictions after separate decoding.
In contrast, PaDO interacts detection-supervised object queries with occupancy queries before panoptic prediction, while interaction tokens and an occupancy--detection alignment loss propagate and regularize their shared context.

\section{Method}
\subsection{Overall Framework}

The overall pipeline of PaDO is illustrated in Fig.~\ref{fig:framework}. Given multi-view camera images, an image backbone and FPN first extract multi-scale image features. Occupancy queries, detection queries, and learnable interaction tokens are jointly updated to exchange dense scene-level and sparse object-level information. The updated tokens feed their shared context back to the image features, allowing both branches to sample refined visual features in subsequent decoding stages. The decoded queries produce semantic occupancy and 3D object detection predictions, while an occupancy--detection alignment loss regularizes their corresponding foreground representations during training. Finally, these predictions are composed to produce panoptic occupancy.

\subsection{Semantic Occupancy and Object Detection Branches}

\textbf{Occupancy branch.}
The occupancy branch follows the superquadric-based semantic occupancy formulation of SuperOcc~\cite{yu2026superocc}, maintaining sparse occupancy queries that parameterize compact 3D primitives, which are splatted into voxel space and aggregated to produce dense semantic occupancy predictions.

\noindent\textbf{Detection branch.}
The detection branch maintains detection-supervised object queries that predict object categories and 3D bounding boxes, providing explicit foreground cues such as location, extent, and orientation.

The two branches operate at different granularities: occupancy queries encode scene-level geometry and semantics, whereas detection queries encode sparse object-level structure.
Rather than treating detection as an auxiliary output, PaDO couples the two query sets throughout decoding through the interaction mechanism described next.

\subsection{Occupancy--Detection--Token Interaction}

To bridge dense occupancy and sparse detection representations, PaDO jointly updates occupancy queries, detection queries, and learnable interaction tokens in a unified query space.
The interaction tokens are not used as an additional prediction head. Instead, they aggregate the shared context generated by occupancy--detection interaction and deliver it to the subsequent feature updating module.

At the $l$-th decoder layer, PaDO forms a joint query sequence by concatenating occupancy queries $\mathbf{Q}^{o}_{l}$, detection queries $\mathbf{Q}^{d}_{l}$, and interaction tokens $\mathbf{T}_{l}$.
The joint sequence is updated through self-attention as:
\begin{equation}
\begin{aligned}
    \relax[
    \mathbf{Q}^{o'}_{l};
    \mathbf{Q}^{d'}_{l};
    \mathbf{T}'_{l}
    ]
    =
    \operatorname{SA}
    \left(
    [
    \mathbf{Q}^{o}_{l};
    \mathbf{Q}^{d}_{l};
    \mathbf{T}_{l}
    ]
    \right),
\end{aligned}
\end{equation}
where $\operatorname{SA}(\cdot)$ denotes the self-attention block for occupancy--detection--token interaction.

Joint self-attention enables information exchange between object-level and scene-level representations, while the updated interaction tokens carry their shared context to the image feature space for subsequent refinement.

\subsection{Token-Based Image Feature Updating}
Query-level interaction alone does not affect the image features that subsequent decoder layers sample from, limiting its downstream effect. Inspired by the token-to-feature updating strategy~\cite{kim2024unveiling}, PaDO uses the updated interaction tokens to refine current-frame image features before subsequent decoding.

Let $\mathbf{F}^{cur}_{l}$ denote the current-frame image features at the $l$-th decoder layer, and let $\mathbf{T}'_{l}$ denote the updated interaction tokens obtained from occupancy--detection--token interaction.
PaDO refines the current-frame image features by cross-attending to the updated interaction tokens:
\begin{equation}
    \mathbf{F}^{cur\prime}_{l}
    =
    \operatorname{CA}
    \left(
    \mathbf{F}^{cur}_{l},
    \mathbf{T}'_{l}
    \right),
\end{equation}
where $\operatorname{CA}(\cdot)$ denotes a cross-attention block in which current-frame image features serve as queries and interaction tokens serve as keys and values.

The updated current-frame features are then combined with unchanged historical-frame features and used for subsequent occupancy and detection feature sampling. Through this feedback mechanism, detection--occupancy interaction affects not only the query representations but also the visual features accessed by the two branches. As a result, later decoding stages can sample image features that are more aware of object-level foreground context while remaining conditioned on the dense scene layout.

\subsection{Occupancy--Detection Alignment Loss}
Although query interaction enables information exchange, voxel-level occupancy supervision and object-level detection supervision can still produce inconsistent representations for the same foreground object.
PaDO therefore aligns occupancy and detection queries assigned to the same ground-truth object, using detached detection representations as object-level targets for occupancy learning.
Let $a^{o}_{i}$ and $a^{d}_{j}$ denote the ground-truth object indices assigned to the $i$-th occupancy query and the $j$-th detection query, respectively.
Occupancy queries use class-aware Hungarian matching based on center distance and class probability, while detection queries use the detector's Hungarian assignment. Both assignments are one-to-one, yielding at most one occupancy--detection pair per object:
\begin{equation}
    \mathcal{P}
    =
    \{(i,j)\mid a^{o}_{i}=a^{d}_{j},\; a^{o}_{i}\neq \varnothing\}.
\end{equation}
Following the representation alignment objective~\cite{yao2025reconstruction}, PaDO aligns these matched pairs at both the feature and semantic levels.

\noindent\textbf{Feature-level alignment.}
Let $\mathbf{e}^{o}_{i}$ and $\mathbf{e}^{d}_{j}$ denote normalized occupancy and detection embeddings for a matched query pair.
The feature-level alignment loss is defined as:
\begin{equation}
\begin{aligned}
    \mathcal{L}_{vf}
    &=
    \frac{1}{|\mathcal{P}|}
    \sum_{(i,j)\in\mathcal{P}}
    \operatorname{ReLU}
    \left(
    1-m_c-
    \cos
    \left(
    \mathbf{e}^{o}_{i},
    \operatorname{sg}(\mathbf{e}^{d}_{j})
    \right)
    \right)
    \\
    &\quad+
    \frac{1}{|\mathcal{P}|^2}
    \sum_{a=1}^{|\mathcal{P}|}
    \sum_{b=1}^{|\mathcal{P}|}
    \operatorname{ReLU}
    \left(
    \left|
    \mathbf{S}^{o}_{ab}
    -
    \mathbf{S}^{d}_{ab}
    \right|
    -m_d
    \right).
\end{aligned}
\end{equation}
Here, $\mathbf{S}^{o}_{ab}$ and $\mathbf{S}^{d}_{ab}$ denote the similarity between two matched objects in the occupancy and detection embedding spaces, respectively.
They are computed as $\mathbf{S}^{o}_{ab}=\mathbf{e}^{o}_{a}(\mathbf{e}^{o}_{b})^{\top}$ and $\mathbf{S}^{d}_{ab}=\operatorname{sg}(\mathbf{e}^{d}_{a})\operatorname{sg}(\mathbf{e}^{d}_{b})^{\top}$.
$m_c$ and $m_d$ are margin values, and $\operatorname{sg}(\cdot)$ denotes stop-gradient.
The first term pulls each matched occupancy query toward its detection counterpart, and the second term aligns pairwise similarity structure across the two embedding spaces by averaging over all pairs, including self-pairs.

\noindent\textbf{Semantic-level alignment.}
Feature-level alignment makes matched occupancy and detection embeddings geometrically close, but it does not directly align their class-level semantics.
Therefore, PaDO further aligns the semantic distributions of matched queries.
Since occupancy and detection are defined over different semantic spaces, occupancy logits are first mapped to the detection class space by $\phi(\cdot)$:
\begin{equation}
\begin{aligned}
    \mathbf{s}^{o}_{i}
    &=
    \operatorname{softmax}
    \left(
    \frac{\phi(\mathbf{p}^{o}_{i})}{\tau}
    \right),
    \\
    \mathbf{s}^{d}_{j}
    &=
    \operatorname{softmax}
    \left(
    \frac{\mathbf{p}^{d}_{j}}{\tau}
    \right),
\end{aligned}
\end{equation}
where $\mathbf{p}^{o}_{i}$ and $\mathbf{p}^{d}_{j}$ denote occupancy and detection logits, respectively, and $\tau$ is the temperature parameter.

The semantic-level alignment loss is defined as:
\begin{equation}
    \mathcal{L}_{kl}
    =
    \frac{\tau^2}{|\mathcal{P}|}
    \sum_{(i,j)\in\mathcal{P}}
    D_{\mathrm{KL}}
    \left(
    \operatorname{sg}(\mathbf{s}^{d}_{j})
    \,\|\,
    \mathbf{s}^{o}_{i}
    \right).
\end{equation}
This term uses the detached detection distribution as an object-level semantic target, encouraging the matched occupancy query to produce a consistent semantic distribution when the detection query is confident about a foreground class.

The final occupancy--detection alignment loss combines feature-level and semantic-level alignment:
\begin{equation}
    \mathcal{L}_{align}
    =
    \lambda_{vf}\mathcal{L}_{vf}
    +
    \lambda_{kl}\mathcal{L}_{kl}.
\end{equation}

PaDO is trained with semantic occupancy supervision, object detection supervision, and occupancy--detection alignment.
The overall training objective is:
\begin{equation}
    \mathcal{L}
    =
    \mathcal{L}_{occ}
    +
    \lambda_{det}\mathcal{L}_{det}
    +
    \lambda_{align}\mathcal{L}_{align}.
\end{equation}
Here, $\mathcal{L}_{\mathrm{occ}}$ and $\mathcal{L}_{\mathrm{det}}$ denote the voxel-level semantic occupancy loss and object-level detection loss, respectively.

\subsection{Panoptic Occupancy Prediction}

At inference time, rather than predicting a separate panoptic mask, PaDO composes panoptic occupancy from semantic occupancy predictions and detection-derived instances. The panoptic grid is initialized from the semantic occupancy prediction with all instance ids set to zero. Scene-class voxels retain their labels while object-class voxels are temporarily suppressed to empty, so object regions appear in the final output only when supported by valid detections. Detection candidates are filtered using the confidence threshold $\theta_{\mathrm{pano}}$ and restricted to predefined object classes, with each detection category mapped to its corresponding occupancy class. Each remaining 3D bounding box $b_j$ is converted into a soft voxel mask.
For a voxel center $\mathbf{x}_v$, PaDO transforms the voxel into the local coordinate system of $b_j$ and computes:
\begin{equation}
    \pi_{vj}
    =
    \sigma
    \left(
    \alpha
    \left(
    1
    -
    \max
    \left(
    \frac{|x^{\mathrm{loc}}_{vj}|}{h^{x}_{j}},
    \frac{|y^{\mathrm{loc}}_{vj}|}{h^{y}_{j}},
    \frac{|z^{\mathrm{loc}}_{vj}|}{h^{z}_{j}}
    \right)
    \right)
    \right),
\end{equation}
where $(x_{vj}^{\mathrm{loc}}, y_{vj}^{\mathrm{loc}}, z_{vj}^{\mathrm{loc}})$ denotes the voxel center in the box coordinate system, $(h_j^x, h_j^y, h_j^z)$ denotes its half-size, $\sigma(\cdot)$ is the sigmoid function, and $\alpha$ controls the sharpness of the mask response, which decreases toward and beyond the box boundary.

When multiple detections overlap, PaDO selects the winning object instance for each voxel using the confidence-weighted mask response:
\begin{equation}
    q_{vj}
    =
    s_j\pi_{vj},
    \qquad
    j^{*}_{v}
    =
    \arg\max_{j}q_{vj},
\end{equation}
where $s_j$ is the confidence score of detection $j$.
To suppress duplicated detections, PaDO computes the ratio between the occupied voxels retained after winner selection and those covered by each thresholded soft mask.
Detections below $\theta_{\mathrm{overlap}}$ are discarded without recomputing voxel winners.

For each surviving detection, the final object mask is defined as:
\begin{equation}
    \mathcal{M}_{j}
    =
    \left\{
    v
    \mid
    j^{*}_{v}=j,\;
    \pi_{vj}\geq\theta_{\mathrm{mask}},\;
    \hat{y}^{\mathrm{sem}}_{v}\neq c_{\mathrm{empty}}
    \right\}.
\end{equation}
Voxels in $\mathcal{M}_{j}$ receive the detection-derived object class and a unique instance ID, restoring object-class instances from detection and potentially overwriting scene-class labels, even when the predicted classes do not match.

\section{Experiments}

\subsection{Experimental Setup}

\noindent\textbf{Datasets and metrics.}
We evaluate panoptic occupancy on Occ3D-nuScenes~\cite{tian2023occ3d}, semantic occupancy on Occ3D-nuScenes and SurroundOcc~\cite{wei2023surroundocc}, and 3D object detection on the nuScenes validation set~\cite{caesar2020nuscenes}.
Following prior works, we evaluate panoptic occupancy using RayPQ, RayPQ\(_{1m}\), RayPQ\(_{2m}\), and RayPQ\(_{4m}\).
For semantic occupancy, we report mIoU and RayIoU on Occ3D-nuScenes and IoU and mIoU on SurroundOcc. For 3D object detection, we report mAP and NDS. The main paper focuses on the Occ3D-nuScenes results, while additional SurroundOcc and simulated PanoBench-CarlaOcc results are provided in the supplementary material.

\noindent\textbf{Implementation details.}
PaDO uses ResNet-50~\cite{he2016deep} with FPN~\cite{lin2017feature} and an input resolution of \(256 \times 704\).
We use the Medium model with 2400 occupancy queries, 644 detection queries, and 50 interaction tokens by default for the main benchmark comparisons and Occ3D-nuScenes ablations, and the Small model for SurroundOcc ablations.
Following previous work, we report 24-epoch results on Occ3D-nuScenes and also evaluate PaDO with a longer 48-epoch schedule.
All SurroundOcc experiments are trained for 24 epochs.
Further implementation details and model configurations are provided in the supplementary material.

\subsection{Main Results on Panoptic Occupancy Prediction}
\begin{table*}[t]
\centering
\small
\setlength{\tabcolsep}{4.8pt}
\renewcommand{\arraystretch}{1.12}

\begin{tabular*}{\textwidth}{
@{}l@{\extracolsep{\fill}}ccc
@{\extracolsep{0pt}\hspace{2\tabcolsep}}
cccc
}
\toprule
Method & Backbone & Input Size ($T{\times}H{\times}W$) & Epoch
& RayPQ
& RayPQ$_{1m}$
& RayPQ$_{2m}$
& RayPQ$_{4m}$ \\
\midrule

OffsetOcc~\cite{marinello2025camera}
& R101 & $1{\times}900{\times}1600$ & 22
& 9.4
& 6.1
& 9.4	
& 12.7 \\

SparseOcc~\cite{liu2024fully}
& R50 & $8{\times}256{\times}704$ & 24
& 14.1
& 10.2
& 14.5
& 17.6 \\

InstanceBEV~\cite{li2025instancebev}
& R50 & $8{\times}256{\times}704$ & 24
& 15.3
& --
& --
& -- \\

Panoptic-FlashOcc~\cite{yu2024panoptic}
& R50 & $8{\times}256{\times}704$ & 24
& 16.0
& 11.9
& 16.3
& 19.7 \\

HyGE-Occ~\cite{kim2025hyge}
& R50 & $8{\times}256{\times}704$ & --
& 17.5
& 13.1
& 17.9
& 21.4 \\

\midrule

PaDO
& R50 & $8{\times}256{\times}704$ & 24
& 21.8
& 15.7
& 22.5
& 27.2 \\

\textbf{PaDO}
& R50 & $8{\times}256{\times}704$ & 48
& \textbf{23.5}
& \textbf{17.5}
& \textbf{24.3}
& \textbf{28.6} \\

\bottomrule
\end{tabular*}

\caption{Panoptic occupancy prediction on Occ3D-nuScenes. Baseline results follow the original papers, except for OffsetOcc, which we re-evaluate using the official evaluation protocol. A dash in the Epoch column indicates that the original paper does not report the training schedule and no public implementation is available to verify it.}
\label{tab:raypq_occ3d_full}
\end{table*}
\begin{table*}[t]
    \centering
    \small
    \setlength{\tabcolsep}{1.5pt}
    \begin{tabular}{@{}lccc@{\hspace{6pt}}cccccc@{}}
    \toprule
    \textbf{Method}
    & \textbf{Backbone}
    & \textbf{Image Size ($T{\times}H{\times}W$)}
    & \textbf{Epoch}
    & \textbf{mIoU}
    & \textbf{RayIoU$_{\mathrm{1m}}$}
    & \textbf{RayIoU$_{\mathrm{2m}}$}
    & \textbf{RayIoU$_{\mathrm{4m}}$}
    & \textbf{RayIoU}
    & \textbf{FPS} \\
    \midrule

    SparseOcc~\cite{liu2024fully}
    & R50 & $8\times256\times704$ & 24
    & 30.9
    & 28.0
    & 34.7
    & 39.4
    & 34.0
    & 20.9 \\

    SparseOcc~\cite{liu2024fully}
    & R50 & $16\times256\times704$ & 24
    & 30.6
    & 29.1
    & 35.8
    & 40.3
    & 35.1
    & 15.9 \\

    P-FlashOcc-Tiny~\cite{yu2024panoptic}
    & R50 & $1\times256\times704$ & 24
    & 29.1
    & 29.1
    & 35.7
    & 39.7
    & 34.8
    & \textbf{41.9} \\

    P-FlashOcc~\cite{yu2024panoptic}
    & R50 & $1\times256\times704$ & 24
    & 29.4
    & 29.4
    & 36.0
    & 40.1
    & 35.2
    & 33.8 \\

    P-FlashOcc~\cite{yu2024panoptic}
    & R50 & $2\times256\times704$ & 24
    & 30.3
    & 31.2
    & 37.6
    & 41.5
    & 36.8
    & 29.8 \\

    P-FlashOcc~\cite{yu2024panoptic}
    & R50 & $8\times256\times704$ & 24
    & 31.6
    & 32.8
    & 39.3
    & 43.4
    & 38.5
    & 26.8 \\

    OPUS~\cite{wang2024opus}
    & R50 & $8\times256\times704$ & 100
    & 35.6
    & 33.7
    & 41.1
    & 46.0
    & 40.3
    & 17.8 \\

    ALOcc-2D-mini~\cite{chen2025alocc}
    & R50 & $16\times256\times704$ & 54
    & 33.4
    & 32.9
    & 40.1
    & 44.8
    & 39.3
    & 30.5 \\

    ALOcc-2D~\cite{chen2025alocc}
    & R50 & $16\times256\times704$ & 54
    & 37.4
    & 37.1
    & 43.8
    & 48.2
    & 43.0
    & 8.2 \\

    ALOcc-3D~\cite{chen2025alocc}
    & R50 & $16\times256\times704$ & 54
    & 38.0
    & \textbf{37.8}
    & \textbf{44.7}
    & \textbf{48.8}
    & \textbf{43.7}
    & 6.0 \\

    SuperOcc~\cite{yu2026superocc}
    & R50 & $8\times256\times704$ & 48
    & 37.4
    & \textbf{37.8}
    & 44.4
    & 48.6
    & 43.6
    & 18.8 \\

    FB-OCC$^{\dagger}$~\cite{li2023fb}
    & R50 & $16 \times 256 \times 704$ & 90
    & 39.1
    & 26.7
    & 34.1
    & 39.7
    & 33.5
    & 10.3 \\

    StreamOcc$^{\dagger}$~\cite{moon2025streaming}
    & R50 & Stream $\times\,256 \times 704$ & 24
    & \textbf{41.9}
    & 34.2
    & 41.9
    & 47.1
    & 41.1
    & 11.9 \\

    \midrule

    PaDO
    & R50 & $8\times256\times704$ & 48
    & 37.1
    & 37.5
    & 44.2
    & 48.3
    & 43.3
    & 8.3 \\

    \bottomrule
    \end{tabular}

    \caption{3D semantic occupancy prediction on Occ3D-nuScenes. $\dagger$ denotes methods trained with LiDAR depth supervision. FPS is measured on a single NVIDIA RTX 4090. PaDO runs at 8.3 FPS without and 4.9 FPS with panoptic composition.}
    \label{tab:occ3d}
\end{table*}

Table~\ref{tab:raypq_occ3d_full} compares PaDO with existing panoptic occupancy methods on Occ3D-nuScenes. At 24 epochs, PaDO achieves 21.8 RayPQ, outperforming the previous state-of-the-art method HyGE-Occ~\cite{kim2025hyge} by 4.3 points. Extending PaDO’s training to 48 epochs further improves RayPQ to 23.5. The panoptic output of the 48-epoch model, which retains object regions only when supported by valid detections, achieves 34.3 mIoU, compared with 37.1 mIoU for the semantic occupancy branch alone.

\subsection{Analysis of Underlying Perception Capabilities}
\begin{table}[t]
\centering
\small
\setlength{\tabcolsep}{2pt}
\renewcommand{\arraystretch}{1.10}

\begin{tabular}{@{}lcccc}
\toprule
Method
& Backbone
& Input Size
& mAP
& NDS \\
\midrule

DETR3D~\cite{wang2022detr3d}
& R101
& $800{\times}1333$
& 30.3
& 37.4 \\

BEVFormer~\cite{li2024bevformer}
& R101
& $900{\times}1600$
& \textbf{44.5}
& \textbf{53.5} \\

\midrule

PETR~\cite{liu2022petr}
& R50
& $384{\times}1056$
& 31.3
& 38.1 \\

GUIDE~\cite{hu2026guide}
& R50
& $256{\times}704$
& 41.0
& \textbf{51.8} \\

PaDO
& R50
& $256{\times}704$
& \textbf{42.2}
& 50.4 \\

\bottomrule
\end{tabular}
\caption{3D object detection on nuScenes validation set.}
\label{tab:detection_nuscenes}
\end{table}
As shown in Table~\ref{tab:occ3d}, PaDO's semantic occupancy branch achieves 37.1 mIoU and 43.3 RayIoU on Occ3D-nuScenes after 48 epochs.
This is within 0.9 mIoU and 0.4 RayIoU of the strongest methods without LiDAR depth supervision, ALOcc-3D~\cite{chen2025alocc} and SuperOcc~\cite{yu2026superocc}.
FB-OCC~\cite{li2023fb} and StreamOcc~\cite{moon2025streaming} reach higher mIoU, but both use LiDAR depth supervision and visibility masks. Table~\ref{tab:detection_nuscenes} further shows that PaDO achieves 42.2 mAP and 50.4 NDS on the nuScenes validation set after 24 epochs. Compared with GUIDE~\cite{hu2026guide} at the same input resolution, PaDO achieves higher mAP while maintaining comparable NDS. Additional semantic occupancy results on SurroundOcc and extended analyses are provided in the supplementary material.

\subsection{Ablation Study}

\subsubsection{Interaction Direction Analysis.}
\begin{table}[t]
\centering
\small
\setlength{\tabcolsep}{5pt}
\renewcommand{\arraystretch}{1.10}
\begin{tabular}{lcccc}
\toprule
Method & RayPQ & mIoU & mAP & NDS \\
\midrule
Parallel & 21.5 & 35.9 & 40.1 & 49.6 \\
Occ$\rightarrow$Det & 21.5 & 36.0 & 40.2 & 49.4 \\
Det$\rightarrow$Occ & 21.1 & 35.6 & 40.5 & 48.6 \\
PaDO & \textbf{21.8} & \textbf{36.3} & \textbf{42.2} & \textbf{50.4} \\
\bottomrule
\end{tabular}
\caption{
Ablation study on interaction direction.}
\label{tab:ablation_interaction_dir}
\end{table}

\begin{figure*}[t]
\centering
\includegraphics[width=\textwidth]{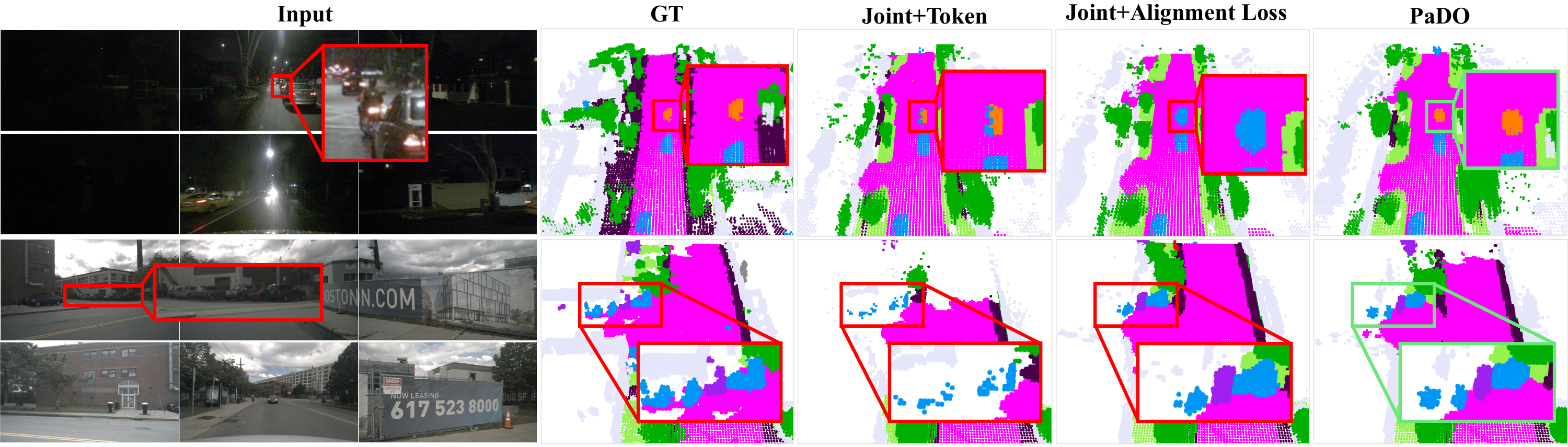}
\caption{Qualitative component analysis of PaDO. Token-based image feature updating helps capture objects with weak visual evidence, while occupancy--detection alignment improves object boundary consistency.}
\label{fig:supp_component_ablation}
\end{figure*}

Table~\ref{tab:ablation_interaction_dir} compares PaDO's joint interaction against a parallel baseline and two one-way variants, Occ$\to$Det and Det$\to$Occ. In the parallel baseline, the two branches make independent predictions, which are then combined through panoptic composition. The one-way variants retain token-based image feature updating and the alignment loss, with attention masks restricting direct query interaction to a single direction within self-attention. The parallel baseline already achieves a competitive RayPQ of 21.5, demonstrating the effectiveness of combining semantic occupancy and object detection for panoptic occupancy prediction. Compared with the parallel baseline, Occ$\to$Det improves mIoU while leaving RayPQ and detection metrics largely unchanged, whereas Det$\to$Occ slightly improves mAP at the cost of RayPQ, mIoU, and NDS. The proposed coupling mechanisms further improve performance across all four metrics, with full PaDO outperforming both one-way variants.

\subsubsection{Component Ablation.}
\begin{table}[t]
\centering
\small
\setlength{\tabcolsep}{1.2pt}
\renewcommand{\arraystretch}{1.05}

\begin{tabular}{@{}lcccccc@{}}
\toprule
Method & Align & Token & RayPQ & mIoU & mAP & NDS \\
\midrule
Joint baseline
& & & 21.3 & 35.6 & 40.6 & 49.6 \\

+ Alignment
& \checkmark & & 21.3 & 35.8 & 40.2 & 49.5 \\

+ Token
& & \checkmark & 21.6 & 35.7 & 41.6 & 50.3 \\

Full PaDO
& \checkmark & \checkmark
& \textbf{21.8}
& \textbf{36.3}
& \textbf{42.2}
& \textbf{50.4} \\
\bottomrule
\end{tabular}

\caption{Component ablation on Occ3D-nuScenes.}
\label{tab:ablation_occ3d}
\end{table}
Table~\ref{tab:ablation_occ3d} evaluates the proposed components on Occ3D-nuScenes using 24-epoch training. The joint baseline uses only self-attention between occupancy and detection queries. Starting from this baseline, token-based image feature updating improves panoptic occupancy and detection performance, while the alignment loss alone has limited effect. Combining both achieves the best performance across all metrics.

\subsection{Qualitative Component Analysis}
\begin{figure*}[t]
\centering
\includegraphics[width=\textwidth, height=0.22\textheight]{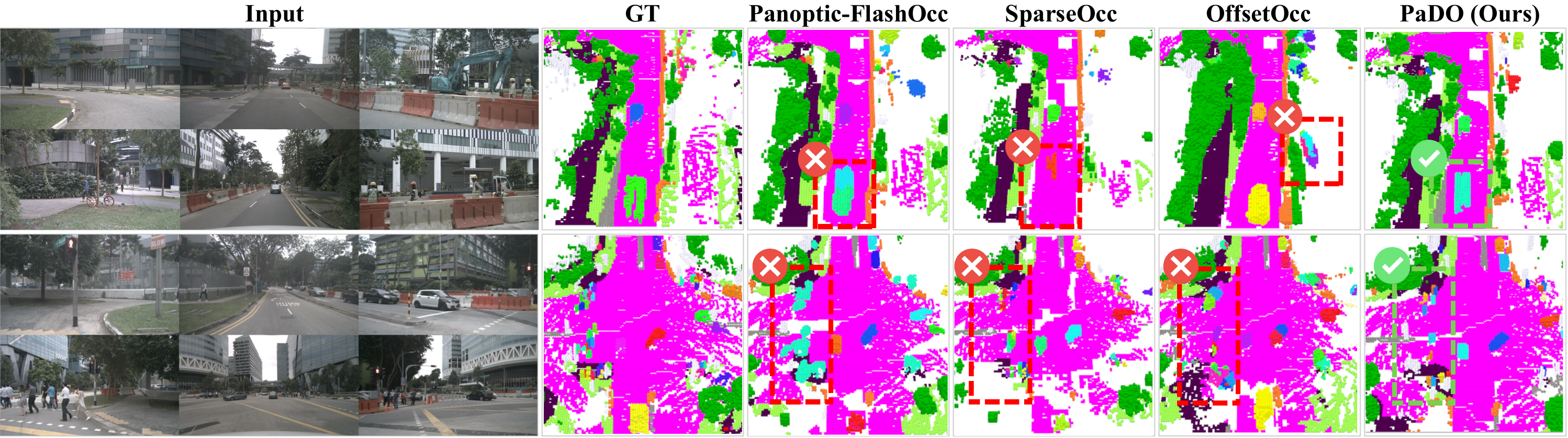}
\caption{
Qualitative results on Occ3D-nuScenes.
Red boxes indicate representative failure cases of previous methods, and green boxes highlight the corresponding PaDO predictions.
}
\label{fig:qualitative}
\end{figure*}

Figure~\ref{fig:supp_component_ablation} shows the two components handling different failure modes. For a small motorcycle under weak night-time evidence, the alignment-only variant misses the object while the token-only variant partially recovers it. For parked vehicles, the token-only variant captures them with noisy boundaries while the alignment-only variant better preserves their shape. The full model handles both cases cleanly, showing that the two components are complementary.

\subsection{Object-Level Analysis}
\begin{table}[t]
\centering
\small
\begin{tabular}{lccc}
\toprule
\multirow{2}{*}{Method}
& \multicolumn{3}{c}{Object-level Recall (\%) $\uparrow$} \\
\cmidrule(lr){2-4}
& Det. & Occ. & Det. \& Occ. \\
\midrule
Parallel & 64.84 & 40.86 & 36.83 \\
PaDO & \textbf{68.71} & \textbf{40.99} & \textbf{38.17} \\
\bottomrule
\end{tabular}
\caption{Object-level recall of each branch and their joint predictions on a common set of ground-truth objects. Det. \& Occ. denotes objects correctly predicted by both branches in the same frame.}
\label{tab:branch_success}
\end{table}

To further investigate the effect of detection--occupancy coupling, we evaluate object-level recall for each branch and their joint predictions on the same set of ground-truth objects. Detailed evaluation criteria are provided in the supplementary material.

As shown in Table~\ref{tab:branch_success}, PaDO improves detection recall while maintaining comparable occupancy recall. More importantly, the proportion of objects correctly predicted by both branches increases from 36.83\% to 38.17\%. These results suggest that the proposed coupling enables the two branches to provide more complementary object-level predictions, facilitating their subsequent panoptic composition.

\subsection{Qualitative Results}

Fig.~\ref{fig:qualitative} compares PaDO with Panoptic-FlashOcc~\cite{yu2024panoptic}, SparseOcc~\cite{liu2024fully}, and OffsetOcc~\cite{marinello2025camera} on Occ3D-nuScenes.
Previous methods produce fragmented or incomplete vehicle predictions and fusion artifacts, whereas PaDO produces more complete and consistent predictions, better separates adjacent pedestrian instances, and preserves the surrounding scene structure.
More qualitative results are provided in the supplementary material and the supplementary video.
\section{Conclusion}
We presented PaDO, a 3D panoptic occupancy framework that couples detection and occupancy queries through interaction tokens and an alignment loss. On Occ3D-nuScenes, PaDO achieves 21.8 RayPQ after 24 epochs, surpassing the previous best result by 4.3 points, and reaches 23.5 RayPQ after 48 epochs while maintaining competitive semantic occupancy and detection performance.

\section{Acknowledgments}
This work was supported by the National Research Foundation of Korea(NRF) grant funded by the Korea government(MSIT) (RS-2026-25481939).
The authors acknowledge the Urban Big data and AI Institute of the University of Seoul supercomputing
resources (\url{http://ubai.uos.ac.kr}) made available for conducting the research reported in this paper.

\bibliography{PaDO}

\end{document}

\maketitle

\section{Implementation Details}

\subsection{Training and Model Configuration}

PaDO is trained using AdamW with a base learning rate of
$2\times10^{-4}$ and a backbone learning rate of
$2\times10^{-5}$, a weight decay of 0.01, and a total
batch size of 8. The learning rate follows cosine
annealing with a 500-iteration linear warmup.
We set $\lambda_{\mathrm{det}}=1.0$,
$\lambda_{\mathrm{align}}=1.0$,
$\lambda_{\mathrm{vf}}=0.05$,
$\lambda_{\mathrm{kl}}=0.01$,
$m_c=0.5$, $m_d=0.25$, and $\tau=2.0$.

On Occ3D-nuScenes, we train PaDO for 24 and 48 epochs.
The semantic occupancy results in Table~2 of the main
paper use the 48-epoch model, while the detection results
in Table~3 and the component ablations use 24 epochs.
All SurroundOcc experiments use 24 epochs.
On four NVIDIA RTX 4090 GPUs, training the Medium model
takes 2 days and 1 hour for 24 epochs and 4 days and
6 hours for 48 epochs, including validation.

The Tiny, Small, Medium, and Large variants use 600,
1,200, 2,400, and 3,600 occupancy queries, respectively.
Tiny and Small each use 300 detection queries, while
Medium and Large each use 644.
The decoder channel width is fixed across variants.
The default Medium model uses six decoder layers and
50 interaction tokens.
Query interaction and token-based image feature updating
are applied at every layer.
Tables~2 and~3 of the main paper report results using
eight temporal frames from six cameras at
$256\times704$ resolution.

\subsection{Query Matching for Alignment Loss}

To construct matched query pairs for the alignment loss,
we average the centers and class logits of the primitives
in each occupancy query and perform class-aware Hungarian
matching using center distance and class probability.
We prioritize queries predicting the ground-truth class
and consider all queries when no same-class prediction
is available.
Detection queries use the detector's Hungarian assignment,
and queries assigned to the same ground-truth object
form a pair.

The alignment loss is applied only to the final decoder
outputs, with at most 64 randomly sampled pairs per image.
The mapping $\phi$ selects the ten corresponding
detection-class logits from the 17 occupancy logits
using fixed indices.

\subsection{Interaction Token Analysis}
\begin{table}[t]
\centering
\small
\begin{tabular}{lcccc}
\toprule
\# Tokens & RayPQ & mIoU & mAP & NDS \\
\midrule
10  & 21.6 & 35.9 & 41.2 & 49.4 \\
25  & \textbf{22.0} & 36.2 & 41.7 & \textbf{50.5} \\
50  & 21.8 & \textbf{36.3} & \textbf{42.2} & 50.4 \\
100 & 21.1 & 36.1 & 41.0 & 49.7 \\
\bottomrule
\end{tabular}
\caption{Effect of the number of interaction tokens on Occ3D-nuScenes.}
\label{tab:token}
\end{table}

In our setting, direct cross-attention from image features to all occupancy and detection queries causes an out-of-memory error on a 24\,GB GPU. Interaction tokens aggregate the shared context into a compact set of tokens, reducing the memory cost of image feature updating. Table~\ref{tab:token} shows the effect of varying the number of interaction tokens. We use 50 tokens as the default, as it offers the most balanced performance across panoptic, semantic occupancy, and detection metrics.

\subsection{Alignment Loss Ablation}
\begin{table}[!t]
\centering
\small
\setlength{\tabcolsep}{5pt}
\renewcommand{\arraystretch}{1.08}

\begin{tabular}{@{}cc|cccc@{}}
\toprule
$\mathcal{L}_{\mathrm{vf}}$
& $\mathcal{L}_{\mathrm{kl}}$
& RayPQ
& mIoU
& mAP
& NDS \\
\midrule

\checkmark
&
& 21.5
& 35.9
& 41.4
& 49.6 \\

&
\checkmark
& 21.5
& 35.6
& 41.6
& 49.4 \\

\checkmark
& \checkmark
& \textbf{21.8}
& \textbf{36.3}
& \textbf{42.2}
& \textbf{50.4} \\

\bottomrule
\end{tabular}

\caption{
Alignment loss ablation on Occ3D-nuScenes.
}
\label{tab:alignloss}
\end{table}

We separately evaluate the feature-level alignment loss $\mathcal{L}_{\mathrm{vf}}$ and the semantic KL alignment loss $\mathcal{L}_{\mathrm{kl}}$ using the Medium model trained for 24 epochs.

Table~\ref{tab:alignloss} shows that feature-level alignment alone yields higher mIoU, while semantic-level alignment alone yields higher mAP. Combining both achieves the best performance across all four metrics.

\subsection{Training Curves}
\begin{figure*}[t]
\centering
\includegraphics[width=\textwidth]{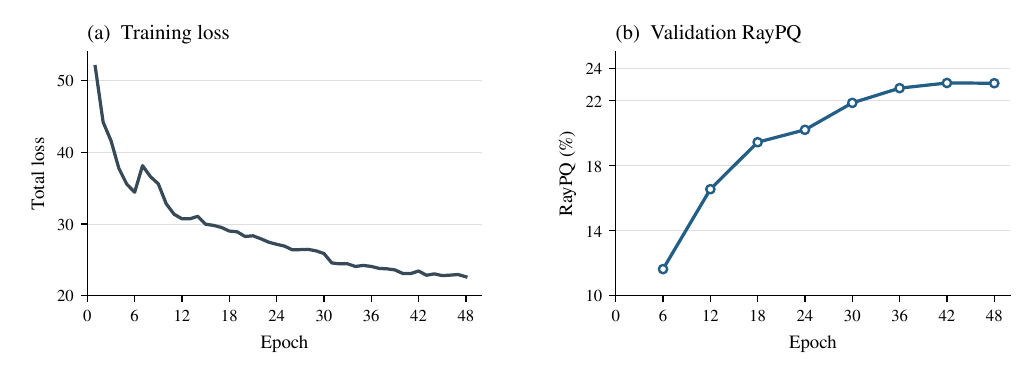}
\caption{Training curves for a separate 48-epoch PaDO run on Occ3D-nuScenes. We report mean training loss per epoch (left) and validation RayPQ every six epochs (right).}
\label{fig:supp_training_curves}
\end{figure*}

Fig.~\ref{fig:supp_training_curves} shows that training loss decreases overall, while validation RayPQ stabilizes near 23 in the final epochs, indicating that model performance has largely saturated. Extending training from 24 to 48 epochs yields only marginal improvements for SparseOcc~\cite{liu2024fully} (13.9 to 14.5 RayPQ) and no improvement for Panoptic-FlashOcc~\cite{yu2024panoptic} (16.6 RayPQ), while PaDO improves from 21.8 to 23.5 RayPQ.

\subsection{Panoptic Post-processing}

On Occ3D-nuScenes, panoptic composition assigns instance IDs to eight thing classes, excluding barrier and traffic cone. The non-empty condition in Eq.~(11) of the main paper is evaluated using the original semantic prediction before thing-class suppression. Voxels assigned to a detection removed by overlap filtering are not reassigned.

\begin{table}[t]
\centering
\footnotesize
\begin{tabular}{@{}lcr@{}}
\toprule
Factor & Setting & RayPQ \\
\midrule
\multirow{3}{*}{Score thresh.\ $\theta_{\mathrm{pano}}$}
 & 0.6 & 20.96 (default) \\
 & 0.7 & 20.91 ($-0.05$) \\
 & 0.8 & 20.71 ($-0.25$) \\
\addlinespace
\multirow{2}{*}{Mask form.}
 & soft & 20.96 (default) \\
 & hard & 21.02 ($+0.06$) \\
\addlinespace
\multirow{5}{*}{Sharpness $\alpha$}
 & 2  & 21.01 ($+0.05$) \\
 & 5  & 21.00 ($+0.04$) \\
 & 10 & 20.96 (default) \\
 & 20 & 21.01 ($+0.05$) \\
 & 50 & 21.04 ($+0.08$) \\
\addlinespace
\multirow{5}{*}{Mask thresh.\ $\theta_{\mathrm{mask}}$}
 & 0.3 & \textbf{21.80 ($+0.84$)} \\
 & 0.4 & 21.45 ($+0.49$) \\
 & 0.5 & 20.96 (default) \\
 & 0.6 & 20.40 ($-0.56$) \\
 & 0.7 & 19.49 ($-1.47$) \\
\addlinespace
\multirow{3}{*}{Overlap thresh.\ $\theta_{\mathrm{overlap}}$}
 & 0.6 & 21.00 ($+0.04$) \\
 & 0.8 & 20.96 (default) \\
 & 0.9 & 21.01 ($+0.05$) \\
\bottomrule
\end{tabular}
\caption{Panoptic post-processing ablation on Occ3D-nuScenes. Each row varies one parameter from the default configuration ($\theta_{\mathrm{pano}}{=}0.6$, soft mask, $\alpha{=}10$, $\theta_{\mathrm{mask}}{=}0.5$, $\theta_{\mathrm{overlap}}{=}0.8$, default RayPQ 20.96).}
\label{tab:ablation_pano_score}
\end{table}

We analyze the panoptic post-processing parameters using the Medium model trained for 24 epochs, varying one parameter at a time. The detection score threshold $\theta_{\mathrm{pano}}$ determines the minimum confidence required for a predicted 3D box to participate in panoptic composition. The mask formulation specifies whether each box is converted into a hard binary voxel mask or a soft voxel mask. For the soft mask, $\alpha$ controls the sharpness of the sigmoid response, while $\theta_{\mathrm{mask}}$ determines which voxels are included as instance candidates. The overlap threshold $\theta_{\mathrm{overlap}}$ filters predicted instances according to the fraction of mask voxels retained after instance assignment.

As shown in Table~\ref{tab:ablation_pano_score}, $\theta_{\mathrm{pano}}=0.6$ gives the best result among the tested score thresholds. Hard and soft masks perform similarly at the default mask threshold, but we retain the soft mask because its support can be adjusted through $\theta_{\mathrm{mask}}$. The results are largely insensitive to $\alpha$ and $\theta_{\mathrm{overlap}}$, whereas reducing $\theta_{\mathrm{mask}}$ from 0.5 to 0.3 improves RayPQ from 20.96 to 21.80. Based on these results, we use $\theta_{\mathrm{pano}}=0.6$, $\alpha=10$, $\theta_{\mathrm{mask}}=0.3$, and $\theta_{\mathrm{overlap}}=0.8$ with the soft mask. With these settings, the 48-epoch model achieves 37.1 mIoU before composition and 34.3 mIoU after composition, with the difference occurring mainly in object classes.

\section{Object-Level Analysis}

\subsection{Object-Level Evaluation}

We describe the evaluation criteria for the object-level
recall reported in Table~6 of the main paper.
Detection success requires a same-class match with a
confidence score of at least 0.6 and a BEV center
distance within 2\,m.
Occupancy success requires a same-class IoU of at
least 0.5 within the union of the ground-truth box
expanded by 1\,m and the visible ground-truth instance.
Joint success requires both branches to correctly
predict the same ground-truth object. All recall values are computed over the same set of
ground-truth objects.

\subsection{Additional Object-Level Analysis}

\begin{table}[tbp]
\centering
\small
\begin{tabular}{@{}llrrr@{}}
\toprule
Dataset & Size & $\Delta$ Obj. IoU & $\Delta$ Recall & $\Delta$ F1 \\
\midrule
\multirow{4}{*}{Occ3D}
 & T & $-0.20$ & $+1.73$ & $-0.28$ \\
 & S & $-0.86$ & $+0.88$ & $-0.94$ \\
 & M & $+0.04$ & $+1.71$ & $+0.07$ \\
 & L & $-0.47$ & $+0.03$ & $-0.46$ \\
\midrule
\multirow{4}{*}{SurroundOcc}
 & T & $-0.41$ & $+0.44$ & $-0.61$ \\
 & S & $+0.38$ & $+1.70$ & $+0.53$ \\
 & M & $+0.15$ & $+0.75$ & $+0.22$ \\
 & L & $-0.18$ & $+0.06$ & $-0.22$ \\
\bottomrule
\end{tabular}
\caption{Differences in object IoU, recall, and F1 between PaDO and SuperOcc~\cite{yu2026superocc} across four model sizes. Each entry is PaDO minus SuperOcc, in percentage points.}
\label{tab:object_recall}
\end{table}

\paragraph{Semantic occupancy.}
Table~\ref{tab:object_recall} reports differences in object IoU, recall, and F1 between PaDO and SuperOcc across model sizes and datasets. Object recall increases in all eight settings, by up to 1.73 points. Object IoU and F1 decrease in five of the eight settings. These results indicate that PaDO better captures object regions, although the increased recall comes with a precision trade-off in some settings.

\begin{table}[t]
\centering
\setlength{\tabcolsep}{3pt}
\begin{tabular}{@{}lcc@{}}
\toprule
Method & \shortstack{Recall\\(\%)} & \shortstack{Precision\\(\%)} \\
\midrule
OffsetOcc~\cite{marinello2025camera} & 20.0 & 21.9 \\
Panoptic-FlashOcc~\cite{yu2024panoptic} & 32.8 & 43.3 \\
PaDO-M (24 epochs) & \textbf{36.0} & \textbf{51.5} \\
\bottomrule
\end{tabular}
\caption{Recall and precision of separated thing instances on Occ3D-nuScenes.}
\label{tab:supp_instance_rp}
\end{table}

\paragraph{Separated instances.}
Table~\ref{tab:supp_instance_rp} evaluates the final panoptic outputs on Occ3D-nuScenes. For each ray distance threshold (1, 2, and 4\,m), we pool instance counts over the eight thing classes to compute recall and precision, then average each metric across the three thresholds. PaDO achieves higher recall and precision than both OffsetOcc and Panoptic-FlashOcc, demonstrating its effectiveness in instance separation. On scene classes, PaDO also achieves 25.4 RayPQ compared with 16.1 for Panoptic-FlashOcc~\cite{yu2024panoptic}.

\paragraph{Instance head comparison.}
Using the same occupancy branch architecture, an instance head trained on instance labels yields 21.2 RayPQ, while late fusion of independently predicted occupancy and detection outputs (Parallel) yields 21.5 RayPQ. Full PaDO achieves 21.8 RayPQ under the same 24-epoch schedule. PaDO thus outperforms both direct instance prediction and late fusion under the same schedule.

\subsection{Attention Visualization}

\begin{figure*}[p]
\centering
\includegraphics[width=\textwidth]{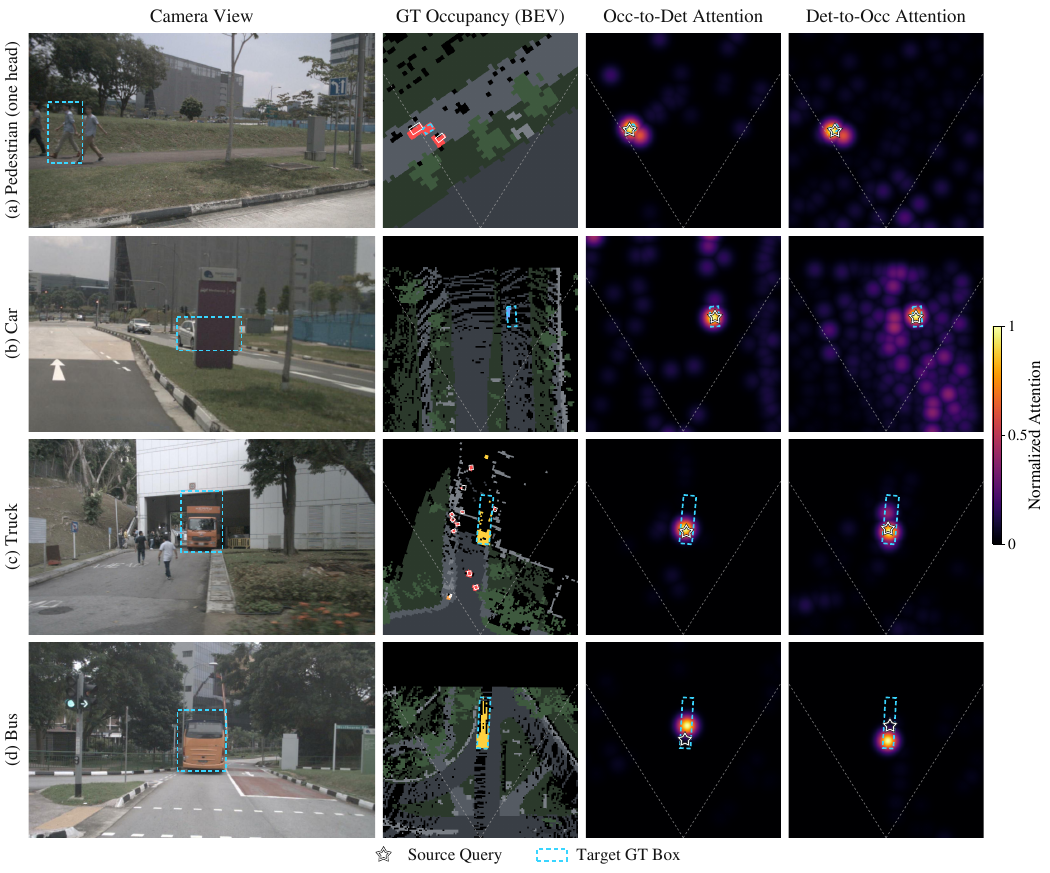}
\caption{Bidirectional attention between occupancy and detection queries in BEV. The star indicates the source query, and the dashed box denotes the target ground-truth object. In both attention directions, high attention weights are concentrated around the corresponding object, illustrating object-level information exchange between the two branches.}
\label{fig:supp_query_attention}
\end{figure*}

Figure~\ref{fig:supp_query_attention} visualizes bidirectional attention between occupancy and detection queries in the final interaction layer. For occupancy and detection queries matched to the same ground-truth object, we visualize their attention weights over queries in the opposite branch in BEV. Occ-to-Det Attention represents the attention weights assigned by an occupancy query to detection queries, while Det-to-Occ Attention represents the reverse direction. Each attention map is normalized by the maximum attention weight over all keys in the corresponding branch.

Across the illustrated object categories, both occupancy and detection queries attend strongly to queries near the same target object. These results illustrate how joint query interaction facilitates object-level information exchange between the two branches despite their different representation granularities.

\section{Model Scaling and Efficiency}

\subsection{Model Size}

\begin{table}[t]
\centering
\small
\setlength{\tabcolsep}{6pt}
\renewcommand{\arraystretch}{1.10}

\begin{tabular}{@{}lcccc@{}}
\toprule
\textbf{Size}
& \textbf{RayPQ}
& \textbf{mIoU}
& \textbf{RayIoU}
& \textbf{FPS} \\
\midrule

Tiny
& 21.5
& 35.5
& 41.4
& \textbf{11.4} \\

Small
& 22.0
& 35.8
& 41.9
& 11.3 \\

Medium
& \textbf{23.5}
& 37.1
& 43.3
& 8.3 \\

Large
& 23.4
& \textbf{37.3}
& \textbf{43.4}
& 6.7 \\

\bottomrule
\end{tabular}

\caption{Model size analysis of PaDO on Occ3D-nuScenes (48-epoch).}
\label{tab:model_size_occ3d}
\end{table}
\begin{table}[t]
\centering
\small
\setlength{\tabcolsep}{8pt}
\renewcommand{\arraystretch}{1.10}

\begin{tabular}{@{}lccc@{}}
\toprule
\textbf{Size}
& \textbf{mIoU}
& \textbf{IoU}
& \textbf{FPS} \\
\midrule

Tiny
& 21.86
& 34.35
& \textbf{11.0} \\

Small
& 23.47
& 36.45
& 10.6 \\

Medium
& 23.98
& 37.11
& 8.3 \\

Large
& \textbf{24.12}
& \textbf{37.31}
& 6.3 \\

\bottomrule
\end{tabular}

\caption{Model size analysis of PaDO on SurroundOcc.}
\label{tab:model_size_surroundocc}
\end{table}
\begin{table}[!t]
\centering
\small
\begin{tabular}{lcc}
\toprule
Method & Latency (ms) & FPS \\
\midrule
SuperOcc (baseline)        & 53.55  & 18.8 \\
PaDO (forward only)     & 121.16 & 8.3  \\
PaDO + panoptic         & 204.22 & 4.9  \\
\bottomrule
\end{tabular}
\caption{Inference latency on the full Occ3D-nuScenes validation split (6{,}019 frames), measured on a single RTX 4090.}
\label{tab:latency}
\end{table}
\begin{table*}[tp]
    \small
    \setlength{\tabcolsep}{1.0pt}
    \renewcommand\arraystretch{1.05}
    \centering
    \begin{tabular}{l|cc|*{16}{c}|c}
        \toprule
 Method
& IoU
& mIoU
& \rotatebox{90}{\textcolor{nbarrier}{$\blacksquare$} barrier}
& \rotatebox{90}{\textcolor{nbicycle}{$\blacksquare$} bicycle}
& \rotatebox{90}{\textcolor{nbus}{$\blacksquare$} bus}
& \rotatebox{90}{\textcolor{ncar}{$\blacksquare$} car}
& \rotatebox{90}{\textcolor{nconstruct}{$\blacksquare$} const. veh.}
& \rotatebox{90}{\textcolor{nmotor}{$\blacksquare$} motorcycle}
& \rotatebox{90}{\textcolor{npedestrian}{$\blacksquare$} pedestrian}
& \rotatebox{90}{\textcolor{ntraffic}{$\blacksquare$} traffic cone}
& \rotatebox{90}{\textcolor{ntrailer}{$\blacksquare$} trailer}
& \rotatebox{90}{\textcolor{ntruck}{$\blacksquare$} truck}
& \rotatebox{90}{\textcolor{ndriveable}{$\blacksquare$} drive. suf.}
& \rotatebox{90}{\textcolor{nother}{$\blacksquare$} other flat}
& \rotatebox{90}{\textcolor{nsidewalk}{$\blacksquare$} sidewalk}
& \rotatebox{90}{\textcolor{nterrain}{$\blacksquare$} terrain}
& \rotatebox{90}{\textcolor{nmanmade}{$\blacksquare$} manmade}
& \rotatebox{90}{\textcolor{nvegetation}{$\blacksquare$} vegetation}
& FPS
\\
        \midrule

        MonoScene~\cite{cao2022monoscene}
        & 23.96
        & 7.31
        & 4.0
        & 0.4
        & 8.0
        & 8.0
        & 2.9
        & 0.3
        & 1.2
        & 0.7
        & 4.0
        & 4.4
        & 27.7
        & 5.2
        & 15.1
        & 11.3
        & 9.0
        & 14.9
        & - \\

        BEVFormer~\cite{li2024bevformer}
        & 30.50
        & 16.75
        & 14.2
        & 6.6
        & 23.5
        & 28.3
        & 8.7
        & 10.8
        & 6.6
        & 4.1
        & 11.2
        & 17.8
        & 37.3
        & 18.0
        & 22.9
        & 22.2
        & 13.8
        & 22.2
        & 3.3 \\

        TPVFormer~\cite{huang2023tri}
        & 11.51
        & 11.66
        & 16.1
        & 7.2
        & 22.6
        & 17.1
        & 8.8
        & 11.4
        & 10.5
        & 8.2
        & 9.4
        & 17.0
        & 8.1
        & 13.6
        & 13.9
        & 10.3
        & 4.9
        & 7.4
        & 2.9 \\

        OccFormer~\cite{zhang2023occformer}
        & 31.39
        & 19.03
        & 18.7
        & 10.4
        & 23.9
        & 30.3
        & 10.3
        & 14.2
        & 13.6
        & 10.1
        & 12.5
        & 20.8
        & 38.8
        & 19.8
        & 24.2
        & 22.2
        & 13.5
        & 21.4
        & - \\

        SurroundOcc~\cite{wei2023surroundocc}
        & 31.49
        & 20.30
        & 20.6
        & 11.7
        & 28.1
        & 30.9
        & 10.7
        & 15.1
        & 14.1
        & 12.1
        & 14.4
        & 22.3
        & 37.3
        & 23.7
        & 24.5
        & 22.8
        & 14.9
        & 21.9
        & 3.3 \\

        GaussianFormer~\cite{huang2024gaussianformer}
        & 29.83
        & 19.10
        & 19.5
        & 11.3
        & 26.1
        & 29.8
        & 10.5
        & 13.8
        & 12.6
        & 8.7
        & 12.7
        & 21.6
        & 39.6
        & 23.3
        & 24.5
        & 23.0
        & 9.6
        & 19.1
        & 2.7 \\

        GaussianFormer-2~\cite{huang2025gaussianformer}
        & 30.56
        & 20.02
        & 20.2
        & 13.0
        & 27.6
        & 30.2
        & 11.2
        & 15.3
        & 12.6
        & 9.6
        & 13.3
        & 22.3
        & 39.7
        & 23.5
        & 25.6
        & 23.2
        & 12.3
        & 20.7
        & 2.8 \\

        QuadricFormer~\cite{zuo2026quadricformer}
        & 31.22
        & 20.12
        & 19.6
        & 13.1
        & 27.3
        & 29.6
        & 11.3
        & 16.3
        & 12.65
        & 9.2
        & 12.5
        & 21.2
        & 40.2
        & 24.3
        & 25.7
        & 24.2
        & 13.0
        & 21.9
        & 6.2 \\

        GaussianWorld~\cite{zuo2025gaussianworld}
        & 33.40
        & 22.13
        & 21.4
        & \textbf{14.1}
        & 27.7
        & 31.8
        & 13.7
        & 17.4
        & 13.7
        & 11.5
        & \textbf{15.1}
        & 23.9
        & 43.0
        & 24.9
        & 28.8
        & 26.7
        & 15.7
        & 24.7
        & 4.4 \\

        SuperOcc~\cite{yu2026superocc}
        & 36.99
        & 23.95
        & \textbf{23.7}
        & 12.1
        & \textbf{28.5}
        & 33.13
        & \textbf{17.4}
        & 17.7
        & 14.6
        & 14.2
        & 12.9
        & \textbf{25.3}
        & \textbf{47.8}
        & \textbf{29.3}
        & \textbf{31.6}
        & \textbf{29.2}
        & 17.3
        & \textbf{28.6}
        & \textbf{18.8} \\

        \midrule

        PaDO
        & \textbf{37.11}
        & \textbf{23.98}
        & 23.4
        & 13.0
        & 28.1
        & \textbf{33.8}
        & 16.9
        & \textbf{19.1}
        & \textbf{15.1}
        & \textbf{14.2}
        & 12.9
        & 25.1
        & 47.7
        & 28.6
        & 31.2
        & 29.0
        & \textbf{17.6}
        & 28.4
        & 8.3 \\

        \bottomrule
    \end{tabular}
    \caption{
    3D semantic occupancy prediction on SurroundOcc.
    FPS is measured on a single RTX 4090 GPU.}
    \label{tab:surroundocc}
\end{table*}
\begin{table}[tbp]
\centering
\small
\setlength{\tabcolsep}{2.0pt}
\renewcommand{\arraystretch}{1.05}

\begin{tabular}{@{}lcccccc@{}}
\toprule
Method & Align & Token & mIoU & IoU & mAP & NDS \\
\midrule
Joint baseline & & & 22.61 & 35.57 & 39.82 & 48.86 \\
+ Alignment & $\checkmark$ & & 22.92 & 35.57 & \textbf{40.42} & \textbf{50.34} \\
+ Token & & $\checkmark$ & 22.65 & 35.31 & 39.46 & 48.50 \\
Full PaDO & $\checkmark$ & $\checkmark$ & \textbf{23.47} & \textbf{36.45} & 40.30 & 49.13 \\
\bottomrule
\end{tabular}

\caption{Component ablation on SurroundOcc using the Small model.}
\label{tab:ablation_surroundocc}
\end{table}

\begin{table}[t]
\centering
\small
\setlength{\tabcolsep}{3pt}
\begin{tabular}{@{}lrrrrr@{}}
\toprule
 & & \multicolumn{4}{c}{RayPQ} \\
\cmidrule(l){3-6}
Method & mIoU & Mean & @1\,m & @2\,m & @4\,m \\
\midrule
SparseOcc        & 15.91 & 14.64 & 10.98 & 14.85 & 18.09 \\
Panoptic-FlashOcc & 10.89 &  4.81 &  2.96 &  4.53 &  6.95 \\
PaDO (Ours) & \textbf{21.04} & \textbf{19.04} & \textbf{13.99} & \textbf{19.33} & \textbf{23.80} \\
\bottomrule
\end{tabular}
\caption{Zero-shot transfer from Occ3D-nuScenes to PanoBench-CarlaOcc.}
\label{tab:carla_zeroshot}
\end{table}

\begin{table}[t]
\centering
\setlength{\tabcolsep}{3pt}
\begin{tabular}{lccccc}
\toprule
\multirow{2}{*}{Method} &
\multirow{2}{*}{IoU} &
\multirow{2}{*}{mIoU} &
\multicolumn{3}{c}{RayPQ} \\
\cmidrule(lr){4-6}
& & & 1m & 2m & 4m \\
\midrule
SparseOcc & 68.5 & 41.7 & 36.5 & 41.7 & 44.1 \\
Panoptic-FlashOcc & 73.8 & 40.9 & 30.6 & 34.8 & 36.8 \\
PaDO & \textbf{79.97} & \textbf{46.54}
& \textbf{43.44} & \textbf{49.84} & \textbf{51.99} \\
\bottomrule
\end{tabular}
\caption{Panoptic occupancy prediction on PanoBench-CarlaOcc at a voxel size of 0.4\,m. Baseline results are taken from PanoBench~\cite{feng2026panobench}.}
\label{tab:carla_benchmark}
\end{table}

Tables~\ref{tab:model_size_occ3d} and \ref{tab:model_size_surroundocc} analyze the effect of model size on Occ3D-nuScenes~\cite{tian2023occ3d} and SurroundOcc~\cite{wei2023surroundocc}, respectively. The Tiny, Small, Medium, and Large variants use 600, 1,200, 2,400, and 3,600 occupancy queries, respectively. Tiny and Small each use 300 detection queries, while Medium and Large each use 644. The decoder channel width is fixed across variants.
On Occ3D-nuScenes, RayPQ increases from 21.5 to 23.5 as the model scales from Tiny to Medium. The Large model slightly improves semantic occupancy performance but provides no additional RayPQ gain. On SurroundOcc, increasing the model scale generally improves semantic occupancy performance at the cost of reduced inference speed. These results show that the Medium variant provides the most balanced panoptic accuracy--efficiency trade-off and is therefore used for the main benchmark comparisons.

\subsection{Decoder Configuration}
A reduced-layer configuration using three of the six layers achieves 21.2 RayPQ at 14.3 FPS for the forward pass.

The three-layer Small model trained for 24 epochs achieves 20.23 RayPQ, 34.93 mIoU, 40.48 mAP, and 50.51 NDS on Occ3D-nuScenes. It runs at 17.82 FPS without and 7.34 FPS with panoptic composition on a single RTX 4090. Compared with the default Medium model, this configuration substantially improves inference speed while maintaining competitive panoptic occupancy performance.

\subsection{Computational Efficiency}

Table~\ref{tab:latency} compares the inference latency of PaDO and SuperOcc on Occ3D-nuScenes using a single RTX 4090. While SuperOcc~\cite{yu2026superocc} runs at 18.8~FPS, PaDO achieves 8.3~FPS for the forward pass and 4.9~FPS including panoptic composition. The composition process requires 83.1 ms per frame, accounting for 40.7\% of the total inference time.

PaDO-M contains 108.69M parameters, compared with 65.50M for SuperOcc-M. The increase mainly comes from the detection decoder (39.24M), while the proposed query interaction and token-based image feature updating require only 3.69M additional parameters.

In a separate latency analysis, joint self-attention and token-based image feature updating take 10.66 and 34.65 ms per frame, respectively, across all six decoder layers. Together, they account for 32.5\% of the forward latency, with image feature updating being the main computational bottleneck of the proposed interaction modules.

\section{Additional Results on SurroundOcc}

\subsection{Semantic Occupancy Results}

Table~\ref{tab:surroundocc} reports semantic occupancy results on
SurroundOcc~\cite{wei2023surroundocc}. PaDO achieves the best overall performance among the compared methods, reaching 37.11 IoU and 23.98 mIoU. Compared with SuperOcc~\cite{yu2026superocc}, PaDO improves the bicycle, car, motorcycle, and pedestrian classes, while it is slightly lower on barrier, bus, construction vehicle, and truck.

\subsection{Component Ablation}

Table~\ref{tab:ablation_surroundocc} evaluates the proposed components on SurroundOcc. The full model achieves the best semantic occupancy performance, while the alignment loss-only variant obtains the highest detection performance. These results indicate that token-based image feature updating and occupancy--detection alignment provide complementary benefits across dense occupancy and object detection.
\section{Qualitative Results}

\subsection{3D Object Detection}

\begin{figure*}[p]
\centering
\includegraphics[width=\textwidth]{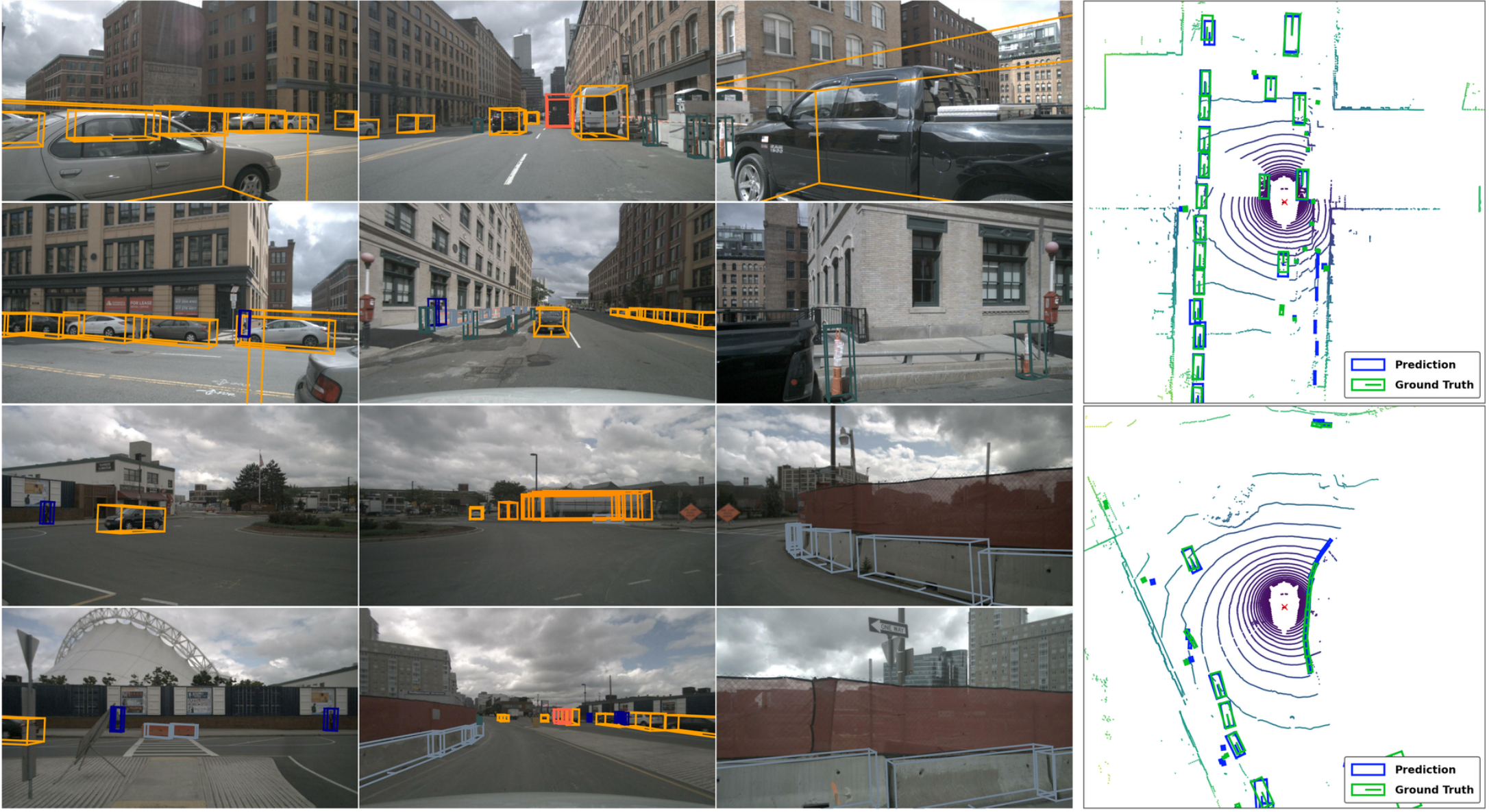}
\caption{
Qualitative 3D object detection results on the nuScenes validation set. On the BEV plane (right), the ground-truth and predictions are drawn in green and blue boxes respectively.
}
\label{fig:supp_det}
\end{figure*}

Figure~\ref{fig:supp_det} presents qualitative results from the detection branch of PaDO on the nuScenes validation set~\cite{caesar2020nuscenes}. The predicted boxes generally align with the ground-truth objects in position and orientation across different driving scenes. These results confirm that the detection branch provides reliable object-level cues for the subsequent panoptic occupancy composition.

\subsection{Panoptic Occupancy Prediction}

\begin{figure*}[p]
\centering
\includegraphics[width=\textwidth]{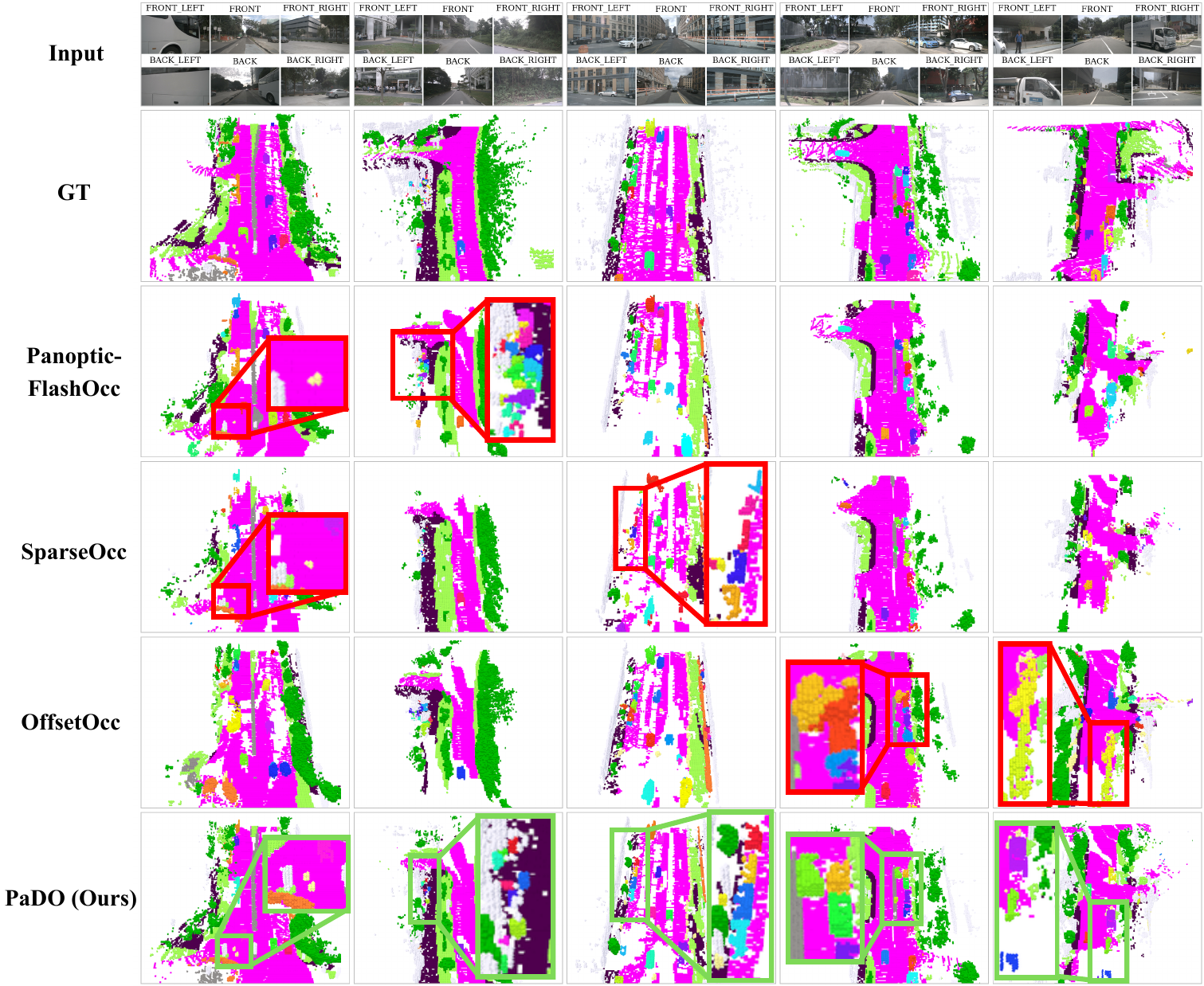}
\caption{Additional qualitative results on Occ3D-nuScenes. Red boxes highlight fragmented, incomplete, or over-expanded foreground regions in baseline predictions. Green boxes mark the corresponding regions in the PaDO predictions.}
\label{fig:supp_qualitative}
\end{figure*}

Figure~\ref{fig:supp_qualitative} compares panoptic occupancy predictions across five scenes from Occ3D-nuScenes. In the highlighted regions, Panoptic-FlashOcc~\cite{yu2024panoptic} produces isolated or fragmented foreground regions, while SparseOcc~\cite{liu2024fully} yields sparse or incomplete foreground predictions. OffsetOcc~\cite{marinello2025camera} recovers more foreground objects but exhibits over-expanded or fused regions in crowded scenes. The corresponding PaDO predictions show more complete foreground regions and clearer separation between adjacent instances in these examples.

\section{Additional Results on PanoBench-CarlaOcc}

\subsection{Experimental Setup}
We evaluate both settings on the 12,000 surround-view validation frames
of PanoBench-CarlaOcc~\cite{feng2026panobench} using the benchmark's
$0.4$\,m voxel grid and official valid mask.

\noindent\textbf{Zero-shot evaluation.}
We apply the Occ3D-nuScenes checkpoints directly to CarlaOcc and
convert the CarlaOcc ground truth to Occ3D-nuScenes labels using the
class mapping released in the official CarlaOcc repository~\cite{feng2026instance}.

\noindent\textbf{In-domain evaluation.}
We train and evaluate PaDO-M using the official CarlaOcc labels.
We train for 20 epochs to match the schedule reported for SparseOcc
and Panoptic-FlashOcc in PanoBench~\cite{feng2026panobench}.
Each input sequence contains eight frames, each with six camera views
at a resolution of $192\times640$. We adapt the occupancy and detection heads to the corresponding classes of the CarlaOcc dataset.

\subsection{Zero-Shot Generalization}
We evaluate the publicly released 24-epoch Occ3D-nuScenes checkpoints
for SparseOcc~\cite{liu2024fully} and Panoptic-FlashOcc~\cite{yu2024panoptic}
alongside our 24-epoch PaDO checkpoint, without additional training on
CarlaOcc. As shown in Table~\ref{tab:carla_zeroshot}, PaDO achieves the
highest mIoU and mean RayPQ. Panoptic-FlashOcc uses camera calibration
parameters as input to its depth network, so differences in calibration
between nuScenes and CarlaOcc may contribute to its lower scores.

\begin{figure*}[t]
\centering
\includegraphics[width=\textwidth]{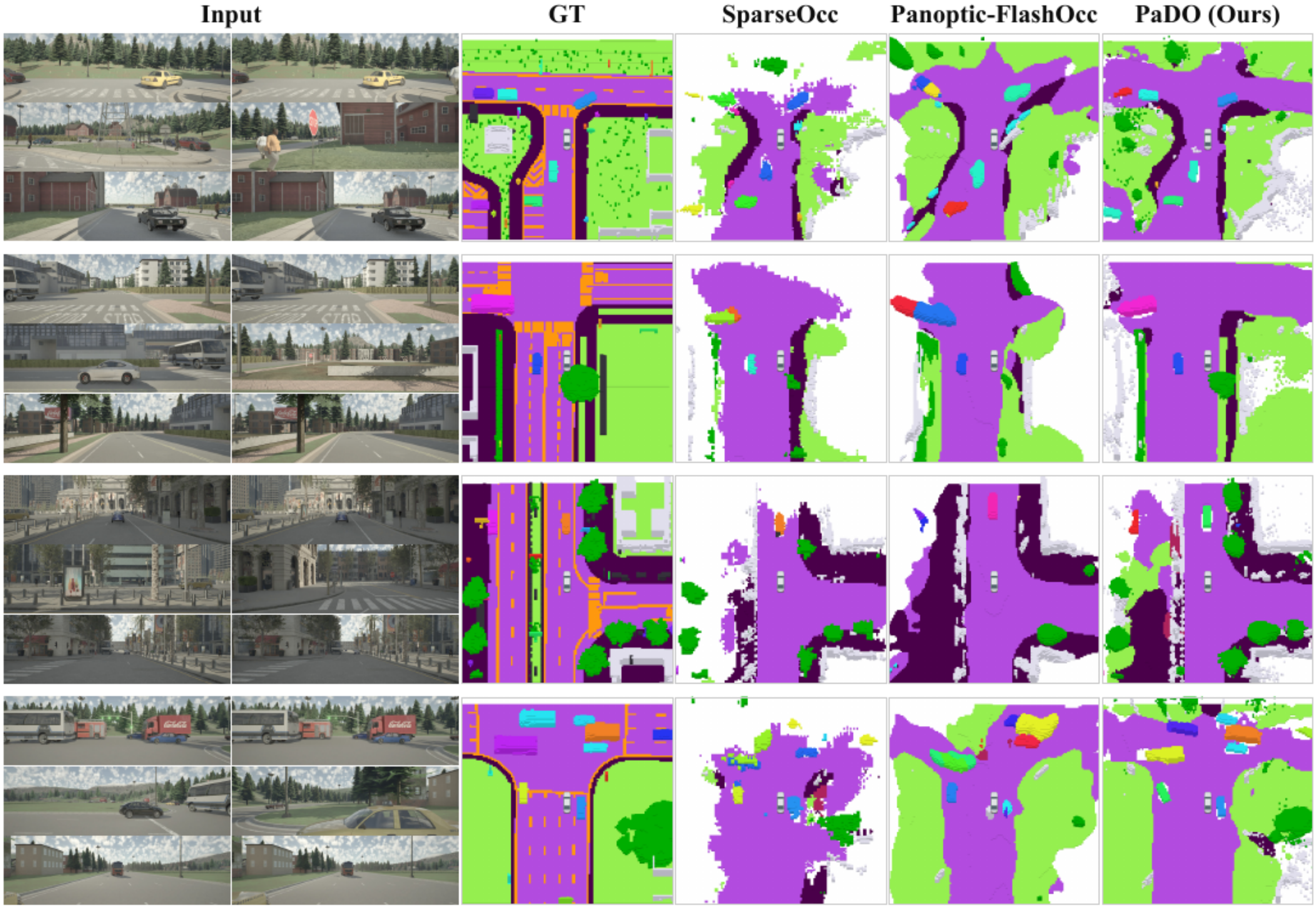}
\caption{Zero-shot predictions on four PanoBench-CarlaOcc validation scenes using models trained on Occ3D-nuScenes.}
\label{fig:carla_zeroshot}
\end{figure*}

Figure~\ref{fig:carla_zeroshot} shows that PaDO captures the overall
road layout and the shapes of individual vehicles across scenes.
Some categories annotated separately in CarlaOcc share a single label
in Occ3D-nuScenes, so PaDO cannot distinguish them in its zero-shot
predictions.

\subsection{In-Domain Performance}
Table~\ref{tab:carla_benchmark} compares PaDO with SparseOcc~\cite{liu2024fully} and Panoptic-FlashOcc~\cite{yu2024panoptic} on PanoBench-CarlaOcc. PaDO achieves the best performance across all reported metrics, reaching 79.97 IoU and 46.54 mIoU for semantic occupancy. For panoptic occupancy, PaDO outperforms SparseOcc by 6.9, 8.1, and 7.9 points in RayPQ at 1, 2, and 4\,m, respectively. These results demonstrate the effectiveness of PaDO on both real-world and simulated datasets.

\begin{figure*}[p]
\centering
\includegraphics[width=\textwidth]{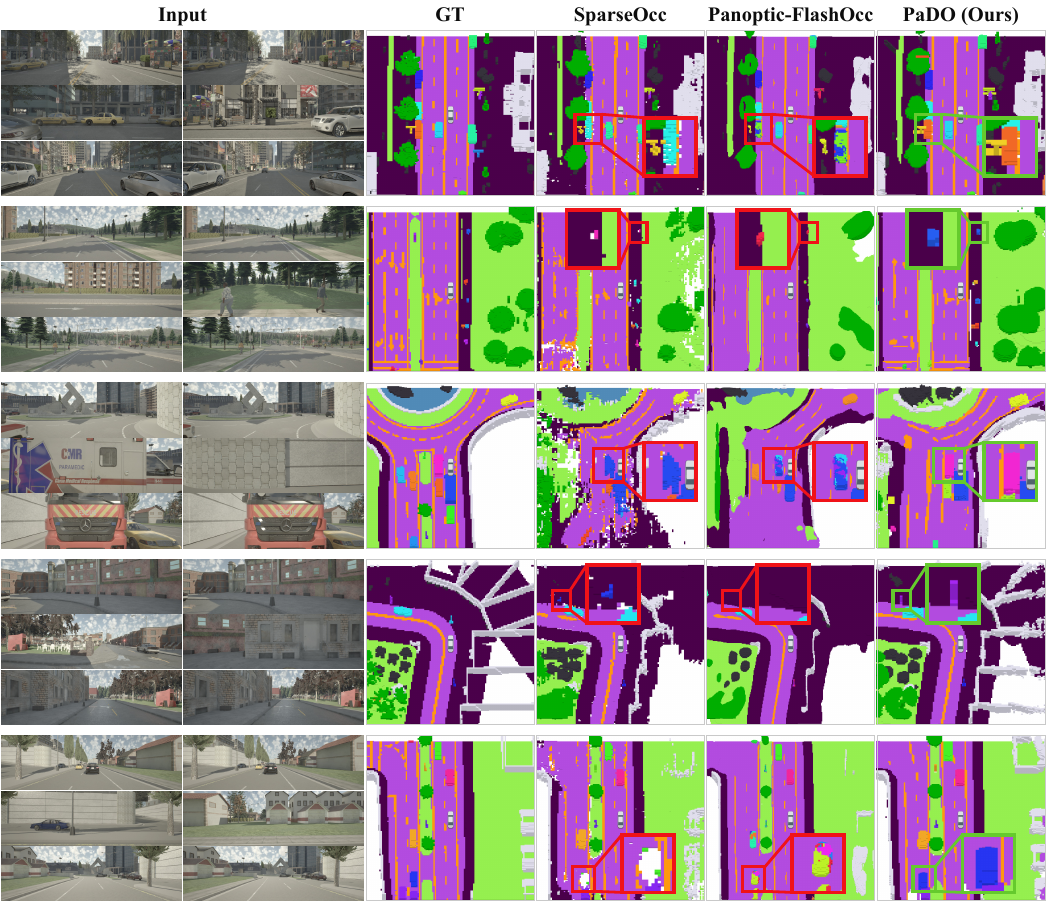}
\caption{Qualitative comparison on PanoBench-CarlaOcc. Red boxes highlight incomplete or missing objects in SparseOcc and Panoptic-FlashOcc, while green boxes highlight the corresponding PaDO predictions. PaDO produces more complete object regions and better preserves object geometry.}
\label{fig:carla_comp}
\end{figure*}

Figure~\ref{fig:carla_comp} presents qualitative comparisons with SparseOcc and Panoptic-FlashOcc using their publicly released CarlaOcc checkpoints. PaDO better captures object extent and geometry, recovering objects that are missed or incompletely predicted by the other methods.
\section{Limitations}
PaDO introduces additional computation through the detection branch, occupancy--detection--token interaction, and token-based image feature updating. Most of this overhead comes from two places: the heavier network forward pass required for joint occupancy--detection decoding, and the panoptic composition step, which currently relies on sequential, threshold-based box-to-voxel assignment rather than a learned or parallelized procedure. This points to two natural directions for improving efficiency: a lighter-weight interaction module, and a faster or learned alternative to the current panoptic composition step. Pursuing either is important for real-time deployment.

\FloatBarrier

\FloatBarrier

\bibliography{PaDO}